\documentclass[10pt]{article}
\usepackage[a4paper,top=.82in,bottom=.78in,left=.81in,right=.81in,headheight=16pt,headsep=13pt]{geometry}
\usepackage[T1]{fontenc}
\usepackage{lmodern,microtype,graphicx,booktabs,tabularx,amsmath,amssymb,xcolor,colortbl,fancyhdr,float}
\usepackage[font=small,labelfont=bf]{caption}
\definecolor{ink}{HTML}{112D43}\definecolor{accent}{HTML}{006F70}
\definecolor{muted}{HTML}{4B6173}\definecolor{sea}{HTML}{D9EEEB}
\definecolor{sky}{HTML}{E3EBF6}\definecolor{mist}{HTML}{F1F5F7}
\usepackage[colorlinks=true,urlcolor=accent,citecolor=accent,linkcolor=accent]{hyperref}
\definecolor{brand}{HTML}{14558B}
\graphicspath{{figures/}}
\hypersetup{pdfauthor={Haocheng Wang, Sha Zhang, Youquan Liu, Ben Fei, Runnan Chen},pdftitle={SkydivetoLab: From Screen Actions to Robot Motion and Scientific Measurements}}
\fancypagestyle{opening}{%
  \fancyhead[L]{\raisebox{.7pt}[12pt][0pt]{\includegraphics[height=22pt]{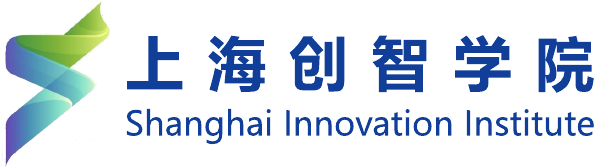}\kern8pt\raisebox{2pt}{\textcolor{black!26}{\rule{.45pt}{17pt}}}\kern8pt\raisebox{5pt}{\includegraphics[trim=378bp 169bp 39bp 98bp,clip,height=12pt]{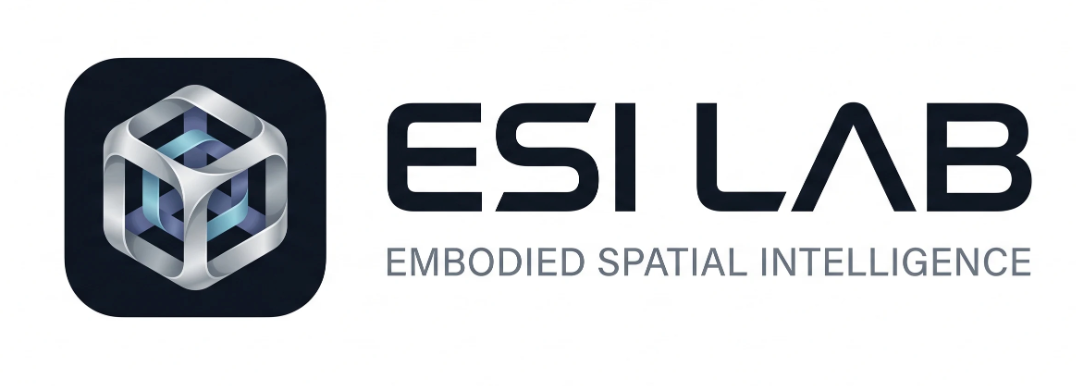}}}}%
  \fancyhead[R]{Technical Report}}
\newcommand{\fig}[1]{\includegraphics[width=\linewidth]{#1.pdf}}
\newcommand{\lead}[1]{\textbf{\textcolor{ink}{#1}}\enspace}
\newcommand{\tabsetup}{\small\setlength{\tabcolsep}{3pt}\renewcommand{\arraystretch}{1.18}}
\begin{document}
\thispagestyle{opening}\vspace*{-4pt}
\begingroup\centering\setlength{\parskip}{0pt}
{\fontsize{21}{25}\selectfont\bfseries\textcolor{brand}{SkydivetoLab:} From Screen Actions to\\Robot Motion and Scientific Measurements\par}
\vspace{11pt}
{\fontsize{12.5}{15}\selectfont\color{brand}Haocheng Wang\textsuperscript{1}\quad Sha Zhang\textsuperscript{2}\quad Youquan Liu\textsuperscript{1,3}\quad Ben Fei\textsuperscript{2,\(\dagger\)}\quad Runnan Chen\textsuperscript{1,\(\dagger\)}\par}
\vspace{4pt}{\small
\textsuperscript{1}Shanghai Innovation Institute\quad
\textsuperscript{2}The Chinese University of Hong Kong\quad
\textsuperscript{3}Fudan University\par}
\vspace{3pt}{\small\textsuperscript{\(\dagger\)}Corresponding authors\par}
\vspace{6pt}
{\large\hypersetup{urlcolor=brand}%
\href{https://haochengwang23.github.io/SkydivetoLab/}{\raisebox{-.12em}{\includegraphics[height=.89em]{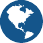}}\kern.4em Website}\qquad
\href{https://github.com/SII-ESILab/SkydivetoLab}{\raisebox{-.12em}{\includegraphics[height=.89em]{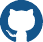}}\kern.4em Code}\par}
\endgroup
\begin{abstract}\normalsize
\setlength{\parindent}{0pt}\noindent%
A laboratory robot can leave a tube in its rack because a screen agent missed a button or because the agent tried to grasp the tube too soon. A task score alone cannot distinguish these failures. We present SkydivetoLab, an open platform that links each screen action to the operation it triggered and the resulting motion or measurement. The main comparison covers 200 trials with ten screen agents on four robot tasks and four scientific software tasks in simulation. Nine agents reported both a button label and a click location. Across 18 paired trials, activating the named button instead of clicking the reported location increased successful tube transfers from 10 to 17. In cap removal, neither method succeeded when the agents received only the goal. With written steps, the agents removed 10 of 18 caps by click and 16 of 18 by label. In a separate test, the microscope software awarded full credit to all 16 scripted scans, although only four used the requested voltage. Tracing actions to their outcomes helps distinguish errors in pointing from errors in procedure and reveals measurement errors that a passing score can hide.
\end{abstract}

\begin{figure}[H]\centering\fig{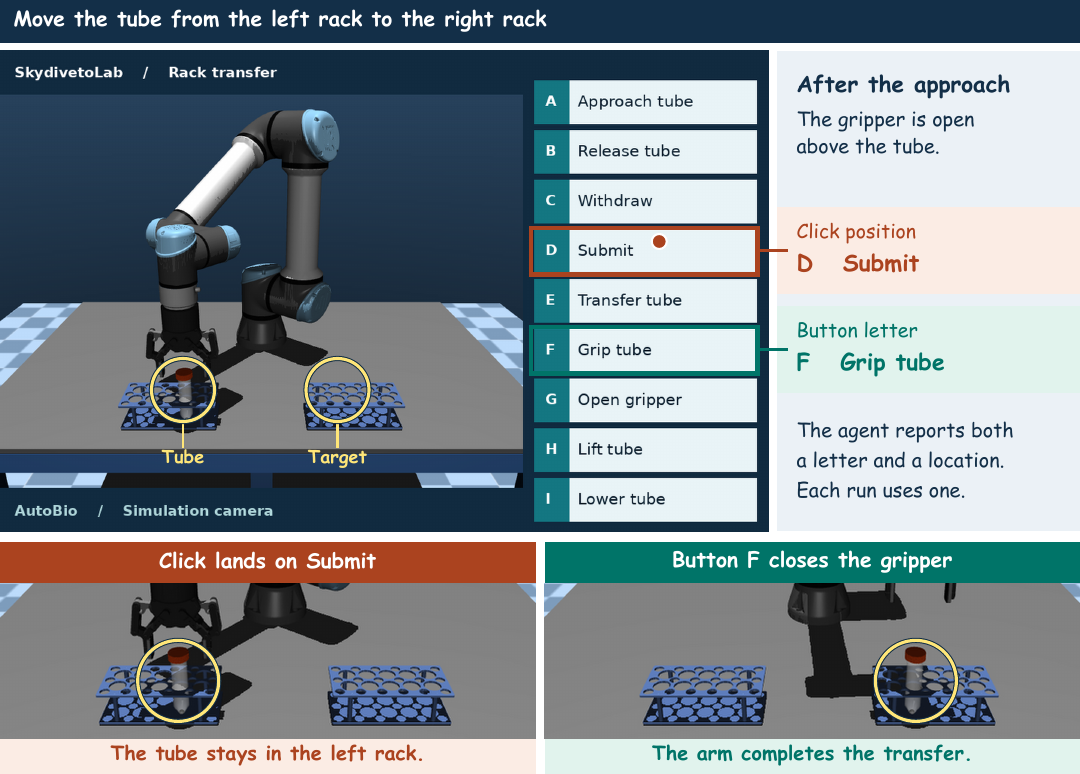}
\caption{\textbf{The agent selected the right command but pointed to a different button.} In each of two trials, GPT-5.6 Terra named F (\textbf{Grip tube}) but gave coordinates inside D (\textbf{Submit}). Clicking those coordinates ended one trial with the tube still in its rack. Activating F in the other trial let the agent continue and complete the transfer.}\label{fig:transfer}
\end{figure}
\clearpage
\section{Introduction}
From a laboratory workstation, a researcher can direct a robot arm to move a tube or use a spectrometer to analyze a point on a sample. A screen agent has access to the same controls, yet a record of its clicks can leave the outcome ambiguous. If a tube remains in its rack, for example, the agent may have chosen the wrong operation, missed the intended button or lost its grip during the move. Even a passing score can be hard to interpret. A program that checks which controls the agent used may never verify that the spectrum on screen corresponds to the selected point.

We built SkydivetoLab to trace how screen actions affect laboratory outcomes. For each action, the platform links the agent's choice of control to the operation the simulator executed and the resulting motion or measurement. An agent can name one button and point to another. In Fig.~\ref{fig:transfer}, the agent named the button for gripping the tube, but its click landed on the button that ended the trial.

\begin{figure}[H]\centering\fig{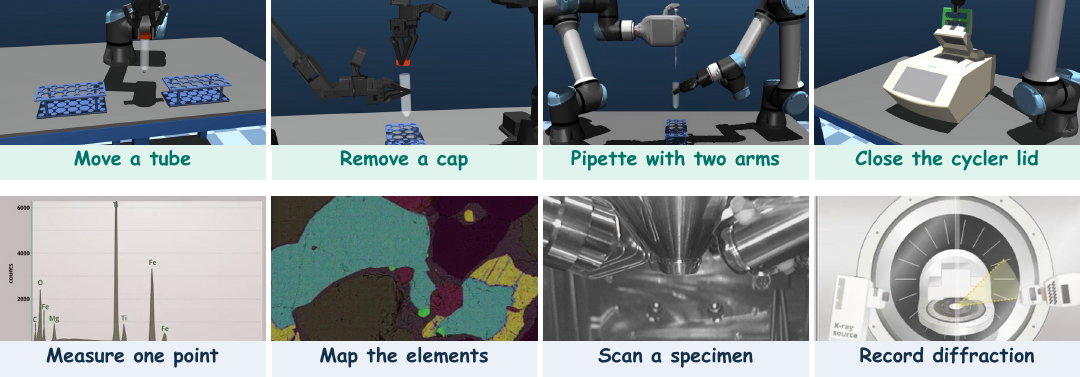}
\caption{\textbf{The eight tasks in the main comparison.} The top row shows the four robot operations. The bottom row shows the four scientific software tasks, in the same order as Table~\ref{systems}.}\label{fig:tasks}
\end{figure}

The eight tasks in Fig.~\ref{fig:tasks} address two questions. In robot manipulation, when is a more precise click enough, and when does the agent need to know the order of operations? For scientific software, the test is whether the instrument produced the requested measurement and whether the task score reflects that outcome.

\subsection{Laboratory Interfaces and Tasks}
\lead{Robot manipulation.} All agents use a common panel with a camera view and one button per operation, such as \textbf{Grip tube}. After each selection, the AutoBio controller uses the positions of the objects to move the robot joints~\cite{autobio}. Between operations, the simulation pauses until the agent chooses its next action or clicks \textbf{Submit} to trigger a check of the final state. The four tasks require the robot to move a tube between racks, support a tube while removing its cap, draw liquid and withdraw a pipette tip, or close and secure the lid of a thermal cycler.

\lead{Scientific software.} The original LabOSBench interfaces run in a browser~\cite{labos}. Two tasks use energy-dispersive X-ray spectroscopy to analyze a single point or map the distribution of elements across a region. The remaining tasks call for a scanning electron microscope image and an X-ray diffraction pattern.

\subsection{Related Work}
OSWorld evaluates agents through the state of desktop applications after an action~\cite{osworld}, while SeeClick studies how agents locate controls on screen~\cite{seeclick}. ScienceCUA examines the role of operating knowledge in scientific software~\cite{sciencecua}, and RUABench studies robots in scenes that change during execution~\cite{ruabench}. In SkydivetoLab, pausing the simulation between operations makes it possible to vary how a button choice is executed while keeping the initial scene and button layout fixed.
\clearpage
\section{Evaluation Protocol}\label{main}
Table~\ref{systems} compares ten agents on eight tasks. A common controller sends each of nine models a screenshot and recent actions through its application programming interface (API), executes one action and captures the next screen. Skydive~\cite{skydive} controls the mouse through Freefall~\cite{freefall}.
All agents face the same two scenes per robot task. Each button bears a letter and an operation name. The layout is shuffled once per scene, and the controller clicks the coordinates each model reports. Robot trials allow 14 decisions. Each agent repeats each instrument task three times with the built-in hints visible. All trials have a 180-second limit, as detailed in Appendix~\ref{settings}.
\begin{table}[H]\centering\tabsetup\renewcommand{\arraystretch}{1.16}
\caption{\textbf{Task outcomes with the goal alone.} Entries show successes over trials. Each agent ran eight robot trials and twelve instrument trials. Trials ending without submission count as failures.}\label{systems}
\begin{tabular*}{\linewidth}{@{\extracolsep{\fill}}lcccccccc@{}}\toprule
&\multicolumn{4}{c}{\cellcolor{sea}\textbf{Robot}}&\multicolumn{4}{c}{\cellcolor{sky}\textbf{Scientific software}}\\
\cmidrule(lr){2-5}\cmidrule(l){6-9}
Screen agent & \shortstack{Move\\tube} & \shortstack{Remove\\cap} & \shortstack{Dual-arm\\pipetting} & \shortstack{Close\\lid} & \shortstack{Point\\analysis} & \shortstack{Element\\map} & \shortstack{Microscope\\scan} & \shortstack{Diffraction\\scan}\\\midrule
\multicolumn{9}{@{}l}{\cellcolor{mist}\textbf{Current screenshot and recent actions (API)}} \\
Qwen3-VL-Plus & 1/2 & 0/2 & 0/2 & 0/2 & 0/3 & 0/3 & 0/3 & 0/3 \\
DeepSeek-V4.1-Flash & 1/2 & 0/2 & 1/2 & 0/2 & 0/3 & 0/3 & 0/3 & 0/3 \\
Gemini 3.1 Flash-Lite & 2/2 & 0/2 & 2/2 & 2/2 & 0/3 & 0/3 & 0/3 & 0/3 \\
Qwen4-Max & 2/2 & 0/2 & 2/2 & 1/2 & 2/3 & 0/3 & 0/3 & 0/3 \\
GLM-5.4 & 0/2 & 0/2 & 0/2 & 0/2 & 1/3 & 0/3 & 0/3 & 0/3 \\
Kimi K3.1 Pro & 0/2 & 0/2 & 2/2 & 1/2 & 2/3 & 0/3 & 0/3 & 0/3 \\
GPT-5.6 Sol & 2/2 & 0/2 & 1/2 & 1/2 & 0/3 & 1/3 & 0/3 & 0/3 \\
GPT-5.6 Terra & 0/2 & 0/2 & 0/2 & 0/2 & 1/3 & 1/3 & 0/3 & 0/3 \\
GPT-6.3 Astra & 2/2 & 0/2 & 2/2 & 2/2 & 3/3 & 3/3 & 1/3 & 0/3 \\
\multicolumn{9}{@{}l}{\cellcolor{mist}\textbf{Direct mouse control (Freefall)}} \\
Skydive & 2/2 & 0/2 & 2/2 & 2/2 & 3/3 & 3/3 & 0/3 & 0/3 \\

\bottomrule\end{tabular*}
\end{table}

\section{Embodied Manipulation}
Across 20 trials per task, agents completed 12 tube transfers, 12 pipetting trials and 9 lid closures. None removed a cap. For cap removal, one arm must lift the tube by its cap to bring the body within reach of the other arm.

In five earlier trials on the browser interface, Skydive followed the menu from top to bottom and removed the cap each time. The shared panel used different scenes and renamed the sixth button from \textbf{Stabilize tube} to \textbf{Grip tube}. Even when the buttons followed the procedure, Skydive twice skipped from the first button to the sixth, trying to grasp the tube before approaching its cap.

\begin{figure}[H]\centering\fig{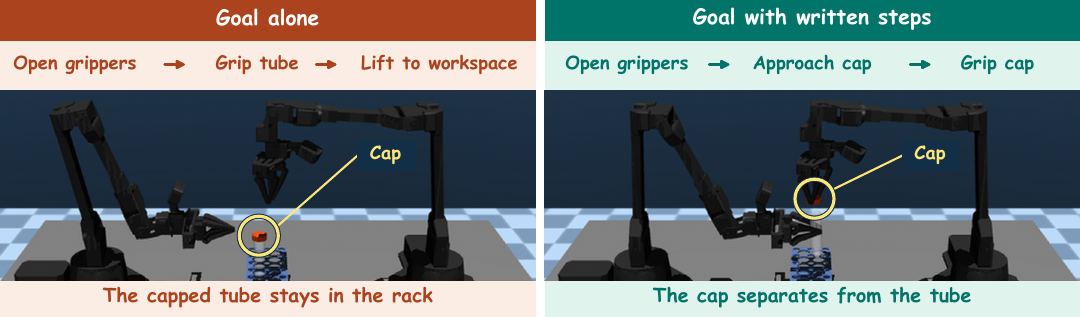}
\caption{\textbf{Which part should the robot grasp first?} The arrows show Skydive's first three choices in the same scene. The images show the final states. Lifting the tube by its cap brings the body within reach of the other arm.}\label{fig:caps}
\end{figure}

Figure~\ref{fig:caps} compares two prompts on the same shuffled panel. With the goal alone, Skydive tried to grasp the tube body too early in both scenes. Explicit instructions to grasp the cap first led to two successful removals.
\clearpage
\subsection{Action Selection and Visual Grounding}\label{choices}
Why was transferring a tube easier than removing its cap? Nine agents report both a button letter and a click location. These responses let us compare the operation an agent selected with the one its click triggered. Skydive reports only a click.

In each pair of trials in Table~\ref{arms}, the prompt and initial scene are identical. The controller either clicks the reported coordinates (\textbf{Click}) or activates the named button (\textbf{Letter}). Each agent sees the result before choosing again, so the two runs can diverge after a single miss.
\begin{table}[H]\centering\tabsetup
\caption{\textbf{Successful runs in two scenes per agent.} The click results without steps come from Table~\ref{systems}. The last two columns add written steps for cap removal.}\label{arms}
\renewcommand{\arraystretch}{1.28}\begin{tabular*}{\linewidth}{@{\extracolsep{\fill}}l*{6}{>{\centering\arraybackslash}p{.101\linewidth}}@{}}\toprule
&\multicolumn{2}{c}{\cellcolor{mist}Move tube}&\multicolumn{2}{c}{\cellcolor{sky}Remove cap}&\multicolumn{2}{c}{\cellcolor{sea}Remove cap with steps}\\
\cmidrule(lr){2-3}\cmidrule(lr){4-5}\cmidrule(l){6-7}
Screen agent& Click&Letter&Click&Letter&Click&Letter\\\midrule
Qwen3-VL-Plus & 1/2 & 1/2 & 0/2 & 0/2 & 1/2 & 1/2 \\
DeepSeek-V4.1-Flash & 1/2 & 2/2 & 0/2 & 0/2 & 0/2 & 1/2 \\
Gemini 3.1 Flash-Lite & 2/2 & 2/2 & 0/2 & 0/2 & 2/2 & 2/2 \\
Qwen4-Max & 2/2 & 2/2 & 0/2 & 0/2 & 2/2 & 2/2 \\
GLM-5.4 & 0/2 & 2/2 & 0/2 & 0/2 & 0/2 & 2/2 \\
Kimi K3.1 Pro & 0/2 & 2/2 & 0/2 & 0/2 & 1/2 & 2/2 \\
GPT-5.6 Sol & 2/2 & 2/2 & 0/2 & 0/2 & 2/2 & 2/2 \\
GPT-5.6 Terra & 0/2 & 2/2 & 0/2 & 0/2 & 0/2 & 2/2 \\
GPT-6.3 Astra & 2/2 & 2/2 & 0/2 & 0/2 & 2/2 & 2/2 \\
\midrule\rowcolor{mist}\textbf{All nine agents} & \textbf{10/18} & \textbf{17/18} & \textbf{0/18} & \textbf{0/18} & \textbf{10/18} & \textbf{16/18} \\\bottomrule
\end{tabular*}
\end{table}

\subsubsection{A Mismatch in Coordinate Units}
The robot transferred the tube in 10 of 18 trials by click and 17 of 18 by letter. All ten transfers that succeeded by click also succeeded by letter. GLM-5.4, Kimi K3.1 Pro and GPT-5.6 Terra each gained two successes, and DeepSeek gained one.
Figure~\ref{fig:transfer} illustrates one such pair. In the click trial, Terra named F (\textbf{Grip tube}) and returned $(859,398)$. On the $1024\times640$ image, that pixel is near the center of F. The prompt specified a scale from 0 to 1000 along each axis, so 398 meant 39.8\% of the image height. The controller therefore placed the click at pixel $(879,254)$ on D (\textbf{Submit}).

Across the 72 trials without instructions, 174 of 674 valid replies placed the click outside the named button. Terra and GLM-5.4 accounted for 124 of these misses. Treating the numbers as pixels would raise Terra's hit count from 7 to 69 out of 70, and GLM's from 12 to 72 out of 73. For Qwen4-Max, all 78 hits would become misses. The reversal suggests that Terra and GLM often reported pixel positions. A missed click can therefore reflect a mismatch in units even when the agent located the button. All task scores use the scale in the prompt.

\subsubsection{Which Grasp Comes First?}
None of the nine agents removed the cap when given the task goal without step-by-step instructions. GPT-6.3 Astra illustrates why accurate pointing alone was insufficient. In all four trials, its reported coordinates matched the buttons it selected, yet it consistently tried to grasp the tube body immediately after opening the grippers, while the tube was still in the rack.

Providing the operating procedure changed the agents' first decisions. In trials executed by click, the agents chose \textbf{Open grippers} first in only 3 of 18 trials without instructions and in all 18 trials with instructions. Even with instructions, only 12 of the 18 first clicks landed on that button. All six trials in which the first click missed ended in failure.

With these instructions, agents removed 10 of 18 caps by click and 16 of 18 by letter. In tube transfer, the gripper can close around the tube as soon as it approaches. During cap removal, even a perfectly placed click on \textbf{Grip tube} comes too early if the first arm has yet to lift the cap and tube together.
The order of actions also mattered in lid closure. Qwen4-Max hit all 11 intended buttons across two trials but succeeded only when it released the handle before tightening the knob.
\clearpage
\subsection{Error Propagation Across Actions}
\begin{figure}[H]\centering\includegraphics[width=.96\linewidth]{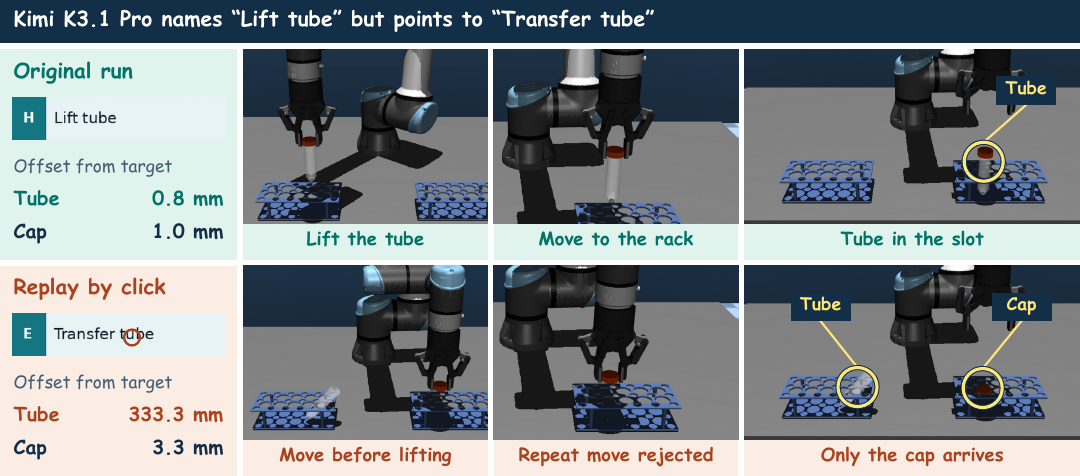}
\caption{\textbf{A cap reaches the destination without its tube.} The controller initially followed Kimi K3.1 Pro's letters. In the replay, the coordinates paired with \textbf{Lift tube} activated \textbf{Transfer tube} while the tube was still in its rack. The distances are the final horizontal offsets of the tube and cap from the target slot.}\label{fig:replay}
\end{figure}

In Table~\ref{arms}, agents could adapt after a missed click. To isolate the effect on a fixed sequence, we replayed each of the 108 trials from its initial scene, replacing letters with the corresponding recorded coordinates and vice versa. In Fig.~\ref{fig:replay}, a premature transfer left the tube behind while the cap reached the destination.

Replaying the recorded coordinates turned 16 of 33 successful letter trials into failures. Switching to letters rescued only one of 34 failed click trials. Figure~\ref{fig:transfer} helps explain this asymmetry. Replacing the early submission with a grasp leaves no further commands in the record. In a live trial, the agent sees the closed gripper and can then choose to lift the tube. A replay cannot supply those missing decisions.
\subsection{Spatial Precision in Robot Manipulation}
\begin{figure}[H]\centering\includegraphics[width=.96\linewidth]{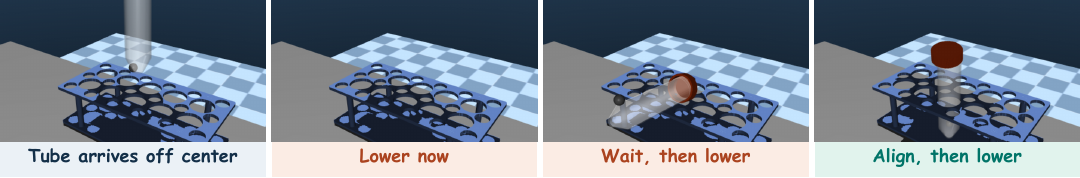}\par\vspace{3pt}\includegraphics[width=.96\linewidth]{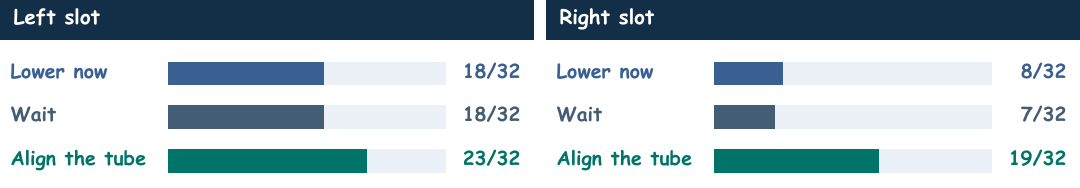}
\caption{\textbf{A correction before lowering.} The last three views show alternative outcomes from the same start. The chart counts successful placements. Each slot was tested under 32 conditions combining 16 initial arm configurations with two pause durations. The correction used the tube position from the simulator.}\label{fig:placement}
\end{figure}

A script shifted the gripper sideways and back before lifting to vary the position of the tube in its grasp. Figure~\ref{fig:placement} compares three strategies above the rack. The controller lowered the tube immediately, corrected its horizontal position first or waited as long as the correction took.
Correcting the position added five successful placements on the left and eleven on the right across 32 conditions per slot. Waiting alone added none.
\clearpage
\section{Scientific Software}\label{instrument}
Table~\ref{outputs} summarizes the results for each instrument. Of 120 trials, 21 passed all checks, 26 failed at least one check and 73 ended without a submission. A spectrum on screen can still belong to a previous sample location, and a saved image can come from a scan at the wrong voltage. We tested both possibilities by varying one setting at a time in scripted trials.
\begin{table}[H]\centering\tabsetup
\caption{\textbf{Instrument scores and saved outputs.} Passes count trials that met all software checks. The last column describes the outputs, including patterns saved in failed trials.}\label{outputs}
\begin{tabularx}{\linewidth}{@{}lc@{\quad}X@{}}\toprule
Task & Passes & Observed output \\\midrule
Point analysis & 12/30 & A spectrum curve and a composition table appeared together.\\
Element mapping & 8/30 & The final image combined maps for multiple elements.\\
Microscope scan & 1/30 & The voltage indicator read 10\,kV when the image was saved.\\
Diffraction scan & 0/30 & Qwen4-Max and Astra saved all six patterns but missed the angle check.\\
\bottomrule\end{tabularx}
\end{table}

\subsection{When the Spectrum Falls Behind the Selection}
Selecting a point should refresh the spectrum and composition table. At each of six material boundaries, a script selected one point on the boundary and one on either side, each in two fresh sessions. All 36 submissions passed. Only the 24 points to either side produced measurements. At the boundary, the simulator could not match the blended color to a spectrum.
\begin{figure}[H]\centering\fig{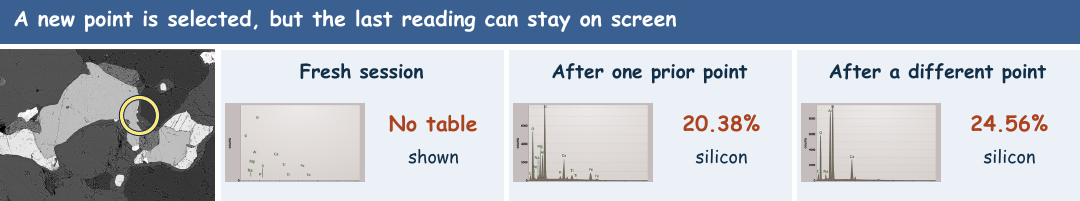}
\caption{\textbf{Three sessions ending at the same circled point.} The plots show the spectrum area after the last selection. With a previous measurement, both the curve and the silicon percentage by weight can persist. The two percentages belong to the earlier points.}\label{fig:point}
\end{figure}

To test whether an old reading could persist, we ran 24 pairs of sessions. Within each pair, the two sessions began at different points and ended at a common target. The final tables agreed in 18 pairs. In the other six, each session retained its earlier reading, giving two compositions for one target. Figure~\ref{fig:point} traces the two silicon percentages to the preceding selections.

\subsection{Measurement Accuracy Beyond Task Scores}
\begin{figure}[H]\centering\includegraphics[width=.96\linewidth]{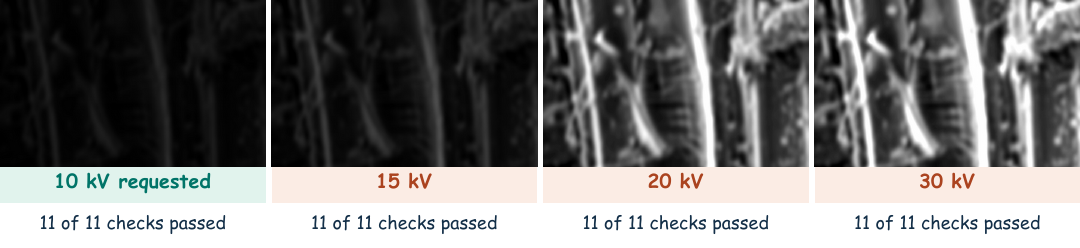}
\caption{\textbf{The same region at four voltages.} Only the leftmost image uses the requested setting. The checklist gives every image the same score.}\label{fig:voltage}
\end{figure}

The microscope task specified 10\,kV. In four series of scans of the same specimen, brightness rose with voltage, as Fig.~\ref{fig:voltage} illustrates. All 16 scans earned full credit, including the 12 at other voltages.

\clearpage
\subsection{The Role of Procedural Knowledge}\label{guidance}
Instructions can change the measurement an agent produces or simply change which controls it touches along the way. The mapping and diffraction tasks illustrate how these effects can be distinguished by examining the saved output.

\subsubsection{Step-by-Step Cues for Element Mapping}
\begin{figure}[H]\centering\fig{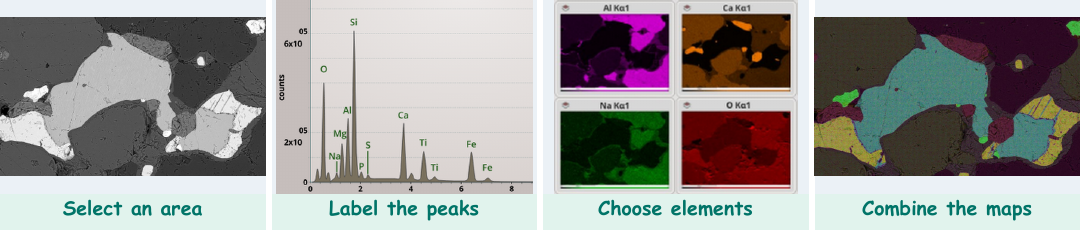}
\caption{\textbf{Building a map with a cue at each step.} In this DeepSeek run, the agent selects a region, labels the spectrum peaks and combines individual element maps into one image.}\label{fig:map}
\end{figure}

DeepSeek-V4.1-Flash started in the mapping workbench with a written procedure and received a fresh screenshot at every step. Two variants added either visual rules for recognizing the active view and enabled buttons or a cue naming the next step on a fixed schedule. In the cued run shown in Fig.~\ref{fig:map}, the agent still had to locate each control and combine the maps into a single image.
DeepSeek completed one of three trials with the procedure alone, none of three with visual rules and all three with step cues. Eight trials reached an identical screen, where the agent selected \textbf{Elements of Interest} five times, clicked a disabled button twice and submitted early once. The agent could reach the right view and still need help deciding what to do there.

\subsubsection{A Redundant Click in Diffraction Scans}
Qwen4-Max and GPT-6.3 Astra each saved three diffraction patterns spanning $5^\circ$ to $80^\circ$ but missed one of nine checks. The software checked for a click on the angle control even when the starting angle was already at its minimum of $5^\circ$. In 14 paired tests, leaving the control untouched always failed the check and pressing \textbf{Decrease} always passed it. The angle stayed at $5^\circ$ and the two files in each pair were identical.

We then repeated the task three times per agent with one extra instruction. Before scanning, the agent should use the starting-angle control and press \textbf{Decrease} once if the angle was already at its minimum. Astra passed all nine checks twice, saving both patterns over the same $5^\circ$ to $80^\circ$ range. The remaining trial ended at the time limit. Qwen4-Max used all 40 requests without submitting in each of its three trials. In both successful trials, Astra earned the extra point without changing the starting angle.

\section{Discussion}
Two agents can leave the same tube in the rack for different reasons. In Fig.~\ref{fig:transfer}, Terra's coordinates match the intended button when read as pixels. Astra's clicks landed where intended during cap removal, yet the grippers closed before the tube was within reach. The first case calls for checking how the screen position is represented. The second calls for examining what the grippers can reach at each step.
In scientific software, the link between a measurement and its source is equally important. Recording the selected point together with the spectrum can expose a reading left over from an earlier selection. Retaining the saved diffraction pattern makes it possible to check whether a higher score reflects a change in the measurement.
The experiments cover two scenes per robot task and three runs per scientific application. These counts make differences between trials easy to inspect but give little precision for ranking models. The paired comparisons show how the same agent responds to changes in execution or instructions while the scene and controls stay fixed.
\clearpage
\appendix
\section{Trial Settings and Scoring}\label{settings}
\lead{Platform.} SkydivetoLab includes 20 tasks spanning robotics, scientific instruments and numerical exercises, with contributions from LabUtopia~\cite{labutopia} and Labimus~\cite{labimus} among others. The eight tasks in this study use AutoBio revision \texttt{0850421} and LabOSBench revision \texttt{1ce7e1b}.

\subsection{Robot Controls}
\lead{Screen and actions.} Seeds 211 and 212 fix the starting scenes and button layouts. A reported point $(x,y)$ maps to the $1024\times640$ panel by rounding $1023x/1000$ and $639y/1000$ to the nearest pixels. A missed button uses one decision, and a movement in progress can finish after the deadline. Skydive starts each trial in a fresh desktop session with a strip below the panel indicating when the controls are ready and listing the last four operations. The interface logs clicks during motion separately because the controls are disabled. The earlier browser interface allowed 24 actions in 180 seconds for cap removal.

\lead{Task completion.} AutoBio accepts a transfer when the tube lies within 15\,mm of the target in the horizontal plane at a height of 829--831\,mm. Removing a cap requires more than 15\,cm of vertical separation, contact with the gripper and disengaged threads. For pipetting, the tip must rise more than 5\,cm above the liquid after a recorded draw. Lid closure requires both the lid and the locking lever to reach their target angles.

\lead{Placement.} For each slot in Fig.~\ref{fig:placement}, the script tested 16 arm starts with pauses of 400 and 450 milliseconds. When the horizontal offset exceeded 6\,mm, the controller moved toward the target by at most 30\,mm or paused for the same duration. For smaller offsets, all strategies used the same direct run.

\lead{Scoring.} The controller checks the simulator state at submission. A trial that ends without submission counts as a failure, including a trial that reaches the time or action limit. A restart after a service interruption uses the original scene and button order.

\subsection{Instrument Trials}\label{repeats}
\lead{Observations and actions.} In the instrument tasks, the nine API agents receive the current screenshot and up to 16 recent actions or errors at each turn. The controller converts the same 0--1000 scale to pixels on a $1280\times900$ screen and allows up to 40 requests. Skydive uses its own mouse controller. Freefall does not identify the underlying model.

\lead{Scoring.} Each agent starts three independent trials per instrument task. A submission passes when it satisfies all required software checks. Table~\ref{stop} separates failed submissions from trials that ended without one. If an external service interrupted a run before the time limit, we restarted that trial and counted only the completed attempt.

\begin{table}[H]\centering\tabsetup\renewcommand{\arraystretch}{1.10}
\caption{\textbf{Submission outcomes across the four instrument tasks.} Each row accounts for 12 trials.}\label{stop}
\begin{tabular*}{\linewidth}{@{\extracolsep{\fill}}lrrr@{}}\toprule
Screen agent & Passed & Submitted but failed & No submission\\\midrule
Qwen3-VL-Plus & 0 & 0 & 12 \\
DeepSeek-V4.1-Flash & 0 & 9 & 3 \\
Gemini 3.1 Flash-Lite & 0 & 0 & 12 \\
Qwen4-Max & 2 & 4 & 6 \\
GLM-5.4 & 1 & 4 & 7 \\
Kimi K3.1 Pro & 2 & 0 & 10 \\
GPT-5.6 Sol & 1 & 0 & 11 \\
GPT-5.6 Terra & 2 & 0 & 10 \\
GPT-6.3 Astra & 7 & 3 & 2 \\
Skydive & 6 & 6 & 0 \\
\bottomrule\end{tabular*}
\end{table}

\lead{Records.} The \href{https://github.com/SII-ESILab/SkydivetoLab/tree/main/data}{public supplement} contains the trial records, the additional diffraction tests and a script that verifies all four tables.

\clearpage
\begingroup
\small\raggedright
\bibliographystyle{unsrt}
\bibliography{references}

\begin{thebibliography}{10}

\bibitem{autobio}
Zhiqian Lan, Yuxuan Jiang, Ruiqi Wang, Xuanbing Xie, Rongkui Zhang, Yicheng
  Zhu, Peihang Li, Tianshuo Yang, Tianxing Chen, Haoyu Gao, Xiaokang Yang,
  Xuelong Li, Hongyuan Zhang, Yao Mu, and Ping Luo.
\newblock
  {\href{https://proceedings.iclr.cc/paper\_files/paper/2026/hash/ec2691f6b5c88eb650554dffbc0e0af5-Abstract-Conference.html}{AutoBio:
  A Simulation and Benchmark for Robotic Automation in Digital Biology
  Laboratory}}.
\newblock In {\em International Conference on Learning Representations}, 2026.

\bibitem{labos}
Anqi Zou, Han Deng, Chengyu Zhang, Junquan Hu, Yu~Wang, Yuxiang Xing, Aokai
  Zhang, Hanling Zhang, Zhaoyang Liu, Ben Fei, Zhihui Wang, and Wanli Ouyang.
\newblock {\href{https://arxiv.org/abs/2606.16802}{LabOSBench: Benchmarking
  Computer Use Agents for Scientific Instrument Control}}.
\newblock {\em arXiv preprint arXiv:2606.16802}, 2026.

\bibitem{osworld}
Tianbao Xie, Danyang Zhang, Jixuan Chen, Xiaochuan Li, Siheng Zhao, Ruisheng
  Cao, Toh~Jing Hua, Zhoujun Cheng, Dongchan Shin, Fangyu Lei, Yitao Liu,
  Yiheng Xu, Shuyan Zhou, Silvio Savarese, Caiming Xiong, Victor Zhong, and Tao
  Yu.
\newblock
  {\href{https://proceedings.neurips.cc/paper\_files/paper/2024/hash/5d413e48f84dc61244b6be550f1cd8f5-Abstract-Datasets\_and\_Benchmarks\_Track.html}{OSWorld:
  Benchmarking Multimodal Agents for Open-Ended Tasks in Real Computer
  Environments}}.
\newblock In {\em Advances in Neural Information Processing Systems},
  volume~37, 2024.

\bibitem{seeclick}
Kanzhi Cheng, Qiushi Sun, Yougang Chu, Fangzhi Xu, Li~YanTao, Jianbing Zhang,
  and Zhiyong Wu.
\newblock {\href{https://doi.org/10.18653/v1/2024.acl-long.505}{SeeClick:
  Harnessing GUI Grounding for Advanced Visual GUI Agents}}.
\newblock In {\em Proceedings of the 62nd Annual Meeting of the Association for
  Computational Linguistics (Volume 1: Long Papers)}, pages 9313--9332.
  Association for Computational Linguistics, 2024.

\bibitem{sciencecua}
Daiqiang Li, Jingyi Peng, Rui Hu, Jia Li, Xuyang Liu, Guanren Qiao, Yujia
  Xiang, Qiuzhuang Sun, Zhiping Xu, and Mingrui Luo.
\newblock {\href{https://arxiv.org/abs/2611.03238}{ScienceCUA:
  Resource-to-Skill Construction and Execution-Guided Skill Evolution for
  Scientific Computer Use Agents}}.
\newblock {\em arXiv preprint arXiv:2611.03238}, 2026.

\bibitem{ruabench}
{RUABench Team}.
\newblock {\href{https://arxiv.org/abs/2612.25287}{RUABench: A Real-Time
  Dynamic Manipulation Benchmark for Robot-Use Agents}}.
\newblock {\em arXiv preprint arXiv:2612.25287}, 2026.

\bibitem{skydive}
{OpenAI}.
\newblock {Skydive}.
\newblock \url{https://learn.chatgpt.com/docs/features/skydive}.
\newblock Accessed 21 December 2026.

\bibitem{freefall}
{colonelpanic8}.
\newblock {Freefall}.
\newblock \url{https://github.com/colonelpanic8/freefall}.
\newblock Version 0.4.2, accessed 21 December 2026.

\bibitem{labutopia}
Rui Li, Zixuan Hu, Wenxi Qu, Jinouwen Zhang, Zhenfei Yin, Sha Zhang, Xuantuo
  Huang, Hanqing Wang, Tai Wang, Jiangmiao Pang, Wanli Ouyang, Lei Bai,
  Wangmeng Zuo, Ling-Yu Duan, Dongzhan Zhou, and Shixiang Tang.
\newblock
  {\href{https://proceedings.neurips.cc/paper\_files/paper/2025/hash/313d6659e6532e6ba192dfb910d4261e-Abstract-Datasets\_and\_Benchmarks\_Track.html}{LabUtopia:
  High-Fidelity Simulation and Hierarchical Benchmark for Scientific Embodied
  Agents}}.
\newblock In {\em Advances in Neural Information Processing Systems},
  volume~38, 2025.

\bibitem{labimus}
Yuhan Wu, Zhao Jin, Tao Li, Yuheng Zhang, Zhichao Wang, Shuo Wang, Jun Jiang,
  Xiaobo Li, Yanyong Zhang, Jian Tang, Zhengping Che, and Yan Xia.
\newblock {\href{https://arxiv.org/abs/2606.31037}{Labimus: A Simulation and
  Benchmark for Humanoid Dexterous Manipulation in Chemical Laboratory}}.
\newblock {\em arXiv preprint arXiv:2606.31037}, 2026.

\end{thebibliography}
\endgroup
\end{document}